\documentclass[letterpaper]{article}
\usepackage[preprint]{aaai2027}

\usepackage[hyphens]{url}
\usepackage{graphicx}
\usepackage{natbib}
\usepackage{caption}
\usepackage{amsmath,amssymb,amsthm,mathtools}
\usepackage{amsfonts}
\usepackage{tikz}

\title{Nested Learning as a Clocked Neural ODE: Convergence and Sparse Updates}
\author{
  Junwei Su\textsuperscript{\rm 1}\protect\thanks{Corresponding authors.},
  Shan Wu\textsuperscript{\rm 2}\protect\footnotemark[1]
}
\affiliations{
  \textsuperscript{\rm 1} University of Science and Technology of China, Hefei, China\\
  \textsuperscript{\rm 2} Hefei University of Technology, Hefei, China\\
  junweisu.cs@gmail.com, wus@hfut.edu.cn\\[.35em]
  \emph{Accepted for publication in the proceedings of the 41st AAAI Conference on Artificial Intelligence (AAAI-27).}
}

\theoremstyle{plain}
\newtheorem{theorem}{Theorem}[section]
\newtheorem{proposition}[theorem]{Proposition}
\newtheorem{corollary}[theorem]{Corollary}

\theoremstyle{definition}
\newtheorem{definition}[theorem]{Definition}
\newtheorem{assumption}[theorem]{Assumption}
\newtheorem{remark}[theorem]{Remark}

\newcommand{\R}{\mathbb{R}}
\newcommand{\E}{\mathbb{E}}
\newcommand{\norm}[1]{\left\lVert #1 \right\rVert}
\newcommand{\abs}[1]{\left\lvert #1 \right\rvert}
\newcommand{\one}{\mathbf{1}}

\begin{document}

\maketitle
\pagestyle{plain}
\thispagestyle{plain}
\begin{abstract}
Nested Learning (NL) treats a neural system as interacting processes whose persistent states update at different frequencies. We ask when such a recursion has a continuous-time meaning and how many writes preserve it. Stacking all persistent quantities, we prove uniform finite-horizon convergence to an augmented Neural Ordinary Differential Equation, with error separated into discretization, cumulative timing mismatch, and update noise. Marginally unbiased learned gates and updates can still induce the wrong drift; our positive criterion controls conditional bias and variance of their product. Inverse-probability clocking debiases context-adaptive gates. A minimax lower bound shows that any conditionally unbiased random clock has root-mean-square error $\Omega(T/\sqrt{J})$ after $J$ expected writes in the sparse regime, attained by Bernoulli gating. For deterministic clocks, exact schedule-only criteria distinguish the physical-time flow from a shared time warp, while relative lag can change even the state-space orbit. A periodic block writing every $q(h)$ micro-steps with $q(h)$-fold amplification has error $O(hq(h))$; universal convergence holds exactly when the longest physical update gap vanishes. Taking $q(h)=\lceil h^{-\beta}\rceil$ with $\beta\in(0,1)$ gives active fraction $\Theta(h^\beta)$ and worst-case error $\Theta(h^{1-\beta})$. Equivalently, regular held-state updates have sharp write complexity $\Theta(1/\epsilon)$ per block at fixed $T$, separating their $1/J$ accuracy from the $1/\sqrt{J}$ random-clock rate. Every globally Lipschitz augmented Neural ODE admits such vanishing-density realizations. Specialization to Continuum Memory Systems and HOPE identifies their required small-increment scaling.
\end{abstract}

\section{Introduction}
\label{sec:introduction}

\paragraph{Background and motivation.}
Neural networks are often described as fixed computations: learning happens during training, then an input passes through learned layers to produce an output. Modern systems increasingly blur this division. While processing data, a model may write short-term memory, update event-driven memory \citep{su2024pres}, adapt hidden parameters, maintain optimizer-like statistics, or consolidate information at several time scales. In 2025, researchers at Google organized this trend as \emph{Nested Learning} (NL) \citep{behrouz2025nested}. NL views a model as interacting learning processes, each with persistent state, incoming context, an update rule, and an update frequency.

Frequency is therefore part of the computation. A fast memory may write every token, a slower memory once per chunk, and another only when a gate fires. Changing these \emph{clocks} may save updates, but may also change the model's behavior. Knowing when timing can be changed safely is important for interpreting NL systems, comparing implementations, and designing sparse schedules without silently changing their meaning.

\paragraph{Problem and existing gap.}
We ask whether a multi-clock NL system has well-defined smooth dynamics when its individual updates become small. More concretely: does the full collection of memories and parameters approach one continuous trajectory? When do two implementations with different update times have the same limiting behavior? How sparse can a periodic schedule become before it changes that behavior?

The original NL work provides the organizing framework, but not a general dynamics theory. Classical asynchronous-learning theory usually studies long-run convergence and commonly requires each component to retain a nonvanishing share of updates \citep{borkar1998asynchronous,borkar2008stochastic}. Numerical analysis already proves convergence for multirate and asynchronous discretizations of a continuous system that is known in advance, including globally Lipschitz ODEs as maximum asynchronicity vanishes \citep{gear1984multirate,lew2004variational,eisenmann2024randomized}. The unresolved NL question runs in the opposite direction: starting from a possibly noisy implementation, when does a schedule-independent flow exist, how can two clocks be compared without first solving that flow, and what is the unavoidable write cost of preserving it?

\paragraph{Challenges and approach.}
A sparse clock does not approach a constant at each step: it alternates between many zero updates and an occasional larger write. Moreover, every memory may depend on every other memory, so a timing error in one block can propagate through the entire system. Amplifying rare writes to preserve their average effect can also magnify noise or threaten stability. These features make a pointwise comparison of clocks misleading.

We collect all persistent quantities---representations, memories, parameters, and optimizer variables---into one \emph{augmented state}. An ordinary differential equation, or ODE, describes how this joint state changes continuously. We study a sequence of increasingly fine implementations indexed by a base step $h$. Rather than requiring a clock to match its average at every micro-step, we track the motion it accumulates over a fixed interval. We separately measure timing mismatch and update noise, then compare the entire discrete trajectory with the augmented ODE.

The paper's central message is simple: an update frequency is not merely a compute budget; it is part of the model's semantics. The useful summary of a clock is not whether it fires on one particular micro-step, but how much \emph{internal time} it has accumulated by every physical time. This viewpoint separates three questions that are easy to conflate: whether a smooth joint trajectory exists, whether a changed schedule visits the same states at a different speed, and how many writes are needed to approximate that trajectory.

\paragraph{Contributions and results.}
First, under explicit smoothness and stability conditions, we prove that the entire discrete NL trajectory follows a unique augmented ODE over any fixed time interval. Its maximum deviation is bounded by three understandable terms: the base step size, accumulated mismatch between actual and average clocks, and accumulated sampling noise. For learned clocks, a counterexample shows why these terms must be controlled jointly: a gate and update can each have the advertised average while their correlation creates a different drift. A matching bias--variance bound shows what replaces those separate checks. We then give a constructive remedy: a randomized gate may depend on the current context, yet dividing each accepted write by its opening probability exactly removes selection bias. This correction exposes an unavoidable variance cost rather than hiding it.

For deterministic schedules, we give exact semantics using only cumulative clocks. A schedule preserves its claimed physical-time dynamics for every globally Lipschitz system exactly when its cumulative lead or lag vanishes. If all blocks instead accumulate the same nonuniform operational time, the model follows the same ODE orbit at a different speed; we give a necessary-and-sufficient test and a quantitative bound for this common time warp. Relative lag between blocks changes even the orbit of a two-block constant-drift system. These tests require neither the unknown trajectory nor an ODE solve.

Second, we give a sharp law for sparse periodic updates. Suppose a block writes once every $q(h)$ micro-steps and multiplies each write by $q(h)$ so that its average motion is preserved. The relevant quantity is not the number of skipped steps by itself, but their physical duration $hq(h)$. If this duration vanishes, the sparse implementation converges to the same ODE with error $O(hq(h))$.

This yields a direct density--accuracy tradeoff. For any $\beta\in(0,1)$, choosing $q(h)=\lceil h^{-\beta}\rceil$ makes each block active on a $\Theta(h^\beta)$ fraction of micro-steps, while its worst-case trajectory error is $\Theta(h^{1-\beta})$. More operationally, uniform error $\epsilon$ takes $\Theta(T/\epsilon)$ regular writes per block. By contrast, every conditionally unbiased random clock has root-mean-square error at least order $T/\sqrt J$ after $J$ sparse expected writes; inverse-weighted Bernoulli timing attains the bound. Random timing therefore needs quadratically many writes in $1/\epsilon$.

Third, we prove a constructive converse: every globally Lipschitz augmented Neural ODE can be implemented by periodic NL updates, including schedules whose active fraction vanishes. Together with the lower bound, this gives an exact universal criterion: such periodic implementations preserve every smooth flow if and only if their longest physical update gap shrinks to zero. The continuous model therefore describes an equivalence class of dense and sparse implementations, not one unique schedule.

Finally, we specialize the theory to Google's CMS and HOPE constructions. CMS chunk sizes become clock periods; growing chunks remain valid only when their continuous-time duration and accumulated chunk residual both vanish. HOPE's six writable memories become augmented-state components. Scaling its generated learning and retention rates places its writes in the required small-increment regime, while fixed nontrivial retention prevents even retention-only dynamics from approaching a continuous trajectory with the same initial state.

\paragraph{Significance.}
For an NL designer, clock choice is therefore a semantic contract, not merely a compute knob. A shared pause or speedup preserves the order of visited states, which may be acceptable when only the final state matters; it does not preserve predictions, decay, deadlines, or interventions tied to physical time. Relative lag is more serious because coupling lets one memory's timing alter another's subsequent updates and thereby change the path itself.

The cumulative-clock tests make these distinctions checkable without simulating the ODE. Two implementations may disagree at every micro-step and still be equivalent because only their accumulated discrepancy survives. Update density may even vanish, but matching lower bounds fix the price: regular timing needs writes linear in inverse target accuracy, whereas conditionally unbiased random timing needs quadratically many. The converse then says that an augmented Neural ODE specifies an equivalence class of implementations rather than one unique schedule. Accuracy beyond these worst-case limits requires extra structure, interpolation between writes, or a different realization class.

\paragraph{Scope and limitations.}
The paper provides continuous-time semantics, not a new architecture or empirical evidence of improved task performance. It concerns small, smooth updates and stable trajectories over fixed intervals. Rare amplified writes can violate stability; inverse-probability correction requires positive, known opening probabilities; abrupt events, diffusion-scale fluctuations, and finite-step optimization require other tools. Vanishing update density is an asymptotic statement and does not by itself prove wall-clock savings. The results therefore do not establish language-model accuracy, continual-learning gains such as those studied with experience replay \citep{su2025continual} and incremental learning on evolving graphs \citep{su2023robust}, or production efficiency. The remainder formalizes the model and states the core claims.
%
\section{Related Work}
\label{sec:related-work}

\paragraph{Nested learning and test-time adaptation.}
\citet{behrouz2025nested} represent a model by interacting optimization problems with distinct context flows and update frequencies. This connects meta-learning and learned optimization \citep{andrychowicz2016learning,finn2017model} with fast weights, linear-attention state, and writable memory \citep{schmidhuber1992learning,graves2014neural,sukhbaatar2015end,ba2016fast,katharopoulos2020transformers,schlag2021linear,irie2021going}. Test-time training, TTT layers, and Titans likewise adapt persistent quantities during inference \citep{sun2020testtime,sun2024ttt,behrouz2025titans}. We isolate their clocked dynamical core rather than a particular architecture.

\paragraph{Multirate recurrent computation.}
Heterogeneous internal clocks appear throughout recurrent architectures. Clockwork RNN, Phased LSTM, hierarchical and fast--slow RNNs, and Skip RNN use fixed, oscillatory, learned, or budgeted update clocks \citep{koutnik2014clockwork,neil2016phased,chung2017hierarchical,mujika2017fast,campos2018skip}. Recurrent gates can also provide quasi-invariance to time transformations of the input \citep{tallec2018can}. These works study prediction and computation, with temporal error patterns also studied in graph prediction \citep{su2025temporal}. Our internal-clock result instead gives a universal if-and-only-if test for whether multi-block timing merely reparameterizes one autonomous ODE orbit; it also permits update density to vanish with the discretization scale.

\paragraph{Continuous-depth models.}
Residual networks motivate an Euler view of depth, while Neural ODEs and their stable, liquid, and controlled variants model continuous flows \citep{he2016resnet,chen2018neuralode,haber2018stable,hasani2021liquid,kidger2020neural}. Augmented Neural ODEs enlarge the state \citep{dupont2019augmented}, and continuous-time fast-weight programmers embed memory updates in differential equations \citep{irie2022neural}. We use augmentation to place every persistent learner in one limiting system, then analyze $h$-dependent clocks rather than expressivity.

\paragraph{Stochastic approximation and optimizer dynamics.}
Our proof uses the ODE method for stochastic approximation \citep{robbins1951stochastic,ljung1977analysis,kushner2003stochastic,borkar2008stochastic,benaim1999dynamics,borkar2000ode}. Asynchronous variants study delays, partial updates, and relative frequencies \citep{tsitsiklis1986distributed,tsitsiklis1994asynchronous,bertsekas1989parallel,borkar1998asynchronous,perkins2013asynchronous,recht2011hogwild}, including stale memory in temporal-graph pipelines \citep{sheng2024mspipe} and, in asynchronous reinforcement learning, stale-gradient alignment \citep{xu2026gac} and replay to decouple rollouts from policy updates \citep{tian2026reflow}; extensions cover set-valued mean fields and finite-time contractive rates \citep{benaim2005differential,qu2020finite}. Most classical variants study long-run behavior with update shares bounded away from zero. Our finite-horizon clocks may have vanishing density with amplified writes. We do not claim a new ODE method; our contribution is the NL-specific error decomposition, exact clock semantics, correlation boundary, and sparse-write frontier. Continuous-time optimizer analyses provide further augmented-state examples \citep{polyak1964some,kingma2015adam,bottou2018optimization,orvieto2019continuous,su2016differential,kovachki2021continuous}.

Inverse-probability weighting is classical \citep{horvitz1952generalization}, as is randomized coordinate optimization \citep{richtarik2014iteration}. We use the device to correct a context-conditioned NL clock and connect its variance to a sharp trajectory-level write law, not as a new estimator.

\paragraph{Numerical analysis and splitting.}
Periodic clocks also resemble first-order ODE schemes \citep{hairer1993solving}, multirate integration with component-dependent step sizes \citep{gear1984multirate,bachmann2025multirate}, operator splitting, and block-coordinate methods \citep{strang1968construction,mclachlan2002splitting,nesterov2012efficiency,richtarik2014iteration}. Most directly, the asynchronous splitting analysis of \citep{lew2004variational}, developed with asynchronous variational integrators, already covers globally Lipschitz ODEs and proves convergence as maximum asynchronicity vanishes. Relaxed-control and chattering theory likewise approximates averaged controls by rapid ordinary switching \citep{artstein1989rapid}. Randomized splitting can exhibit a square-root accuracy penalty \citep{eisenmann2024randomized}. Our deterministic bounds use these classical principles. The NL-specific contribution gives exact physical/orbit semantics and the learned-gate correlation boundary. Its random lower bound ranges over every conditionally unbiased clock and is attained by inverse-weighted Bernoulli gating, rather than analyzing one prescribed splitter.

\paragraph{Multi-time-scale dynamics.}
After clock averaging, slow--fast and singular-perturbation tools apply \citep{tikhonov1952systems,borkar1997two,konda2004convergence,kokotovic1986singular,farazmand2020multiscale}, with discrete-time actor--critic analysis providing another example of step-size separation \citep{su2026ppo}. A supplementary result in the extended version eliminates a contractive fast level only after deriving the augmented ODE. The next section maps CMS and HOPE to that state space; our claims concern smooth small steps, not finite-step empirical gains.
%
\section{Nested Learning on an Augmented State Space}
\label{sec:setup}

\subsection{State Space and Update Rule}

Let
\[
\begin{gathered}
\Theta = \Theta^{(1)} \times \cdots \times \Theta^{(L)}
\subseteq \R^{d_1} \times \cdots \times \R^{d_L},\\
\theta = \big(\theta^{(1)},\ldots,\theta^{(L)}\big),
\end{gathered}
\]
where each $\Theta^{(\ell)}$ is an open domain and each block $\theta^{(\ell)}$ represents one level of the learning system, such as a representation state, a parameter block, or an optimizer memory. We use the product Euclidean norm on $\Theta$. Because the limit compares a family of systems as $h\downarrow0$, the stream, context space, and update maps may depend on $h$; we suppress that dependence when it does not affect the argument.

\begin{definition}[Clocked NL core]
\label{def:nl}
Fix a base step size $h>0$, a data stream $\{X_k\}_{k\ge 0}$, and blockwise update maps
\[
G_\ell : \Theta \times \mathcal{X} \to \R^{d_\ell},
\qquad \ell=1,\ldots,L.
\]
An NL process is a recursion of the form
\begin{equation}
\label{eq:nl}
\theta^{(\ell)}_{k+1}
=
\theta^{(\ell)}_k
+ h\, a_{\ell,k}(h)\, G_\ell(\theta_k,X_{k+1}),
\qquad \ell=1,\ldots,L,
\end{equation}
where $a_{\ell,k}(h)\ge 0$ encodes the clock and magnitude of the update applied to level $\ell$ at iteration $k$.
\end{definition}

This definition captures the NL ingredients needed below: each level has persistent state, receives joint context through $(\theta_k,X_{k+1})$, and follows its own clock. State, context, update rule, and clock map respectively to an ODE block, vector-field dependence, drift, and effective coefficient; stacking the learners gives a product-space vector field. A zero coefficient means that a level is idle.

\subsection{Connection to CMS and HOPE}
\label{sec:memory-example}
In the Continuum Memory System (CMS), level $\ell$ writes once per chunk of size $C_\ell$ \citep{behrouz2025nested}. After scaling each within-chunk learning rate as $h$ times a bounded rate, its boundary update has clock coefficient $C_\ell\one\{k\equiv r_\ell\pmod{C_\ell}\}$. Thus CMS is a periodic instance of Definition~\ref{def:nl}: its timing error is $O(h\max_\ell C_\ell)$, while sampling and within-chunk drift remain separate residual errors.

HOPE's six writable memories become six coupled state blocks. Scaling its generated learning rate as $\eta=h\widetilde\eta$ and retention as $\alpha=1-h\lambda$ turns each write into $h$ times a finite joint drift. Fixed nontrivial retention instead makes an order-one first jump and cannot converge uniformly to a continuous trajectory with the same nonzero initial state. The extended version derives both claims from the published updates.

\subsection{Mean Drifts and the Candidate Continuous-Time Limit}

Fix deterministic reference drifts $g_\ell:\Theta\to\R^{d_\ell}$. In a stationary mean-field model, the canonical choice is
\[
g_\ell(\theta) := \E\big[G_\ell(\theta,X_1)\big],
\qquad \ell=1,\ldots,L,
\]
but the theorem itself does not require the observed stream to be independent or stationary. Write its residual relative to the chosen drift as
\[
\xi_{k+1}^{(\ell)} := G_\ell(\theta_k,X_{k+1}) - g_\ell(\theta_k).
\]
All temporal dependence and mean mismatch is thereby placed in $\xi_{k+1}^{(\ell)}$ and controlled through its cumulative clock-weighted sum in Assumption~\ref{ass:noise}. Then \eqref{eq:nl} becomes
\begin{equation}
\label{eq:nl-decomp}
\theta^{(\ell)}_{k+1}
=
\theta^{(\ell)}_k
+ h\, a_{\ell,k}(h)\, g_\ell(\theta_k)
+ h\, a_{\ell,k}(h)\, \xi_{k+1}^{(\ell)}.
\end{equation}

We seek a continuous-time limit with blockwise coefficients $c_1,\ldots,c_L \ge 0$:
\begin{equation}
\label{eq:ode}
\dot{\theta}^{(\ell)}(t) = c_\ell g_\ell(\theta(t)),
\qquad \ell=1,\ldots,L,
\qquad \theta(0)=\theta_0.
\end{equation}
Equation \eqref{eq:ode} is the promised augmented Neural ODE interpretation of the NL core: the full state $\theta$ contains all levels, while $c_\ell$ is the effective update rate induced by clock frequency and magnitude. Choosing some $c_\ell$ much smaller than others yields a slow--fast system.

Nonautonomous drifts with smoothly varying context are covered by adjoining a clock state $\dot\tau=1$; discontinuous events require hybrid theory and are outside our scope. All block-valued discrepancies below are concatenated vectors in the same product space as $\theta$.

Let $A_k=(a_{1,k}(h),\ldots,a_{L,k}(h))$ and define the pre-step history
\[
\mathcal{F}_k:=\sigma(\theta_0,X_1,\ldots,X_k,A_0,\ldots,A_{k-1}).
\]
Thus $\theta_k$ is $\mathcal{F}_k$-measurable. A predictable clock $A_k$ is already $\mathcal{F}_k$-measurable; a fresh random clock is drawn after this history and is recorded, together with $X_{k+1}$, in $\mathcal{F}_{k+1}$. The conditional assumptions below specify the allowed dependence between these quantities.

\subsection{Standing Assumptions}

Fix a horizon $T>0$ and a compact convex set $\mathcal{K}\subseteq \Theta$ containing the initial condition. The four assumptions below express a simple idea: the mean dynamics must be smooth, the trajectories must remain controlled, and neither timing errors nor data noise may accumulate into a macroscopic displacement.

\begin{assumption}[Drift bounds]
\label{ass:regularity}
There exist constants $L_g,M_g>0$ such that, for every $\ell$, $g_\ell$ is defined on an open neighborhood of $\mathcal K$ and
\[
\begin{gathered}
\norm{g_\ell(\theta)-g_\ell(\theta')}
\le L_g \norm{\theta-\theta'},
\qquad
\norm{g_\ell(\theta)} \le M_g,\\
\forall\,\theta,\theta'\in\mathcal{K},
\end{gathered}
\]
\end{assumption}

\begin{assumption}[Trajectory stability]
\label{ass:stability}
For all sufficiently small $h$, the NL iterates generated by \eqref{eq:nl} remain in $\mathcal{K}$ for $0\le k\le \lfloor T/h \rfloor$ almost surely (deterministically in mean field), and the ODE solution of \eqref{eq:ode} remains in $\mathcal{K}$ on $[0,T]$.
\end{assumption}

\begin{assumption}[Clock-averaging error]
\label{ass:clock}
Define the accumulated discrepancy
\begin{align}
\label{eq:clock-error}
R_{h,m} &:=
\big(R_{h,m}^{(1)},\ldots,R_{h,m}^{(L)}\big), \notag\\
R_{h,m}^{(\ell)}
&:=
\sum_{k=0}^{m-1}h\big(a_{\ell,k}(h)-c_\ell\big)g_\ell(\theta_k),
\notag\\
\eta_h(T)&:=
\sup_{0\le m\le \lfloor T/h \rfloor}\norm{R_{h,m}}.
\end{align}
Assume $\eta_h(T)\to 0$ in probability as $h\downarrow 0$. For deterministic clocks, this is ordinary deterministic convergence.
\end{assumption}

\begin{assumption}[Noise control]
\label{ass:noise}
Define the accumulated noise term
\begin{align}
\label{eq:noise-error}
M_{h,m} &:=
\big(M_{h,m}^{(1)},\ldots,M_{h,m}^{(L)}\big), \notag\\
M_{h,m}^{(\ell)}
&:=
\sum_{k=0}^{m-1}h a_{\ell,k}(h)\xi_{k+1}^{(\ell)},
\notag\\
N_h(T)&:=
\sup_{0\le m\le \lfloor T/h \rfloor}\norm{M_{h,m}}.
\end{align}
Assume $N_h(T)\to 0$ in probability. In the deterministic mean-field setting, $N_h(T)\equiv 0$.
\end{assumption}

\paragraph{Plain-language summary.}
Assumptions~\ref{ass:regularity} and \ref{ass:stability} rule out explosive or discontinuous behavior on the interval being studied. Assumption~\ref{ass:clock} measures how far the actual timing of updates moves the state from what the average clock predicts; $\eta_h(T)$ is the largest such accumulated displacement. Assumption~\ref{ass:noise} does the same for sampling error; $N_h(T)$ is the largest accumulated noisy displacement. The assumptions do not require every micro-step to resemble the ODE. They require only that these discrepancies cancel over time.

\begin{remark}[A schedule-only discrepancy]
\label{rem:clock}
Assumption~\ref{ass:clock} does not require pointwise clock convergence. In deterministic mean field it is verifiable from the raw schedule. Define
\[
\begin{aligned}
D_{\ell,h}(T)&:=\sup_{m\le\lfloor T/h\rfloor}
\abs{\sum_{k=0}^{m-1}h(a_{\ell,k}(h)-c_\ell)},\\
D_h(T)&:=\sum_{\ell=1}^L D_{\ell,h}(T),\\
A_h(T)&:=\sum_{\ell=1}^L\sum_{k<\lfloor T/h\rfloor}h a_{\ell,k}(h).
\end{aligned}
\]
Summation by parts gives the drift-independent test
\begin{equation}
\label{eq:raw-clock-test}
\eta_h(T)\le D_h(T)
\big(M_g+L_gM_gA_h(T)\big).
\end{equation}
Clock nonnegativity also gives
\[
A_h(T)\le T\sum_{\ell=1}^Lc_\ell+D_h(T).
\]
Thus $D_h(T)\to0$ implies Assumption~\ref{ass:clock} without evaluating the trajectory-weighted discrepancy. Theorem~\ref{thm:clock-criterion} shows that this raw discrepancy is also necessary for a schedule to preserve every constant drift, making it the exact universal statistic rather than just a convenient upper bound.
\end{remark}
%
\section{Core Results}
\label{sec:main-results}

We derive an ODE limit, correct learned-gate bias, classify deterministic clock semantics, and determine sharp write costs. Proofs and secondary extensions are in the extended version on arxiv.

For $t_k:=kh$ and $n_h:=\lfloor T/h\rfloor$, let $\bar\theta_h(t)=\theta_k$ for $t\in[t_k,t_{k+1})$ denote the piecewise-constant interpolation of the NL iterates.

\subsection{From Clocked Updates to One Continuous Trajectory}

\paragraph{How to read the error terms.}
The base step $h$ measures ordinary discretization error. The clock term $\eta_h(T)$ measures motion caused by updating at different times than the average ODE prescribes. The noise term $N_h(T)$ measures accumulated sampling error. These are trajectory-level quantities: individual steps may look irregular even when their total effect is small.

\begin{theorem}[Forward consistency]
\label{thm:forward}
Suppose Assumptions~\ref{ass:regularity}--\ref{ass:noise} hold, and let $\theta(\cdot)$ be the unique solution of \eqref{eq:ode} on $[0,T]$. Then there exists a constant $C_T>0$, depending only on $T$, $L_g$, $M_g$, and $\sum_{\ell=1}^L c_\ell$, such that
\begin{equation}
\label{eq:forward-bound}
\sup_{t\in[0,T]}
\norm{\bar\theta_h(t)-\theta(t)}
\le
C_T\big(h+\eta_h(T)+N_h(T)\big).
\end{equation}
Consequently, if $\eta_h(T)\to0$ and $N_h(T)\to0$ in probability as $h\downarrow0$, then $\bar\theta_h$ converges uniformly to $\theta$ on $[0,T]$ in probability.
\end{theorem}

\paragraph{Interpretation.}
Imagine plotting every evolving memory, parameter, and optimizer variable at once. Theorem~\ref{thm:forward} says that this joint discrete path stays close to one smooth path. The bound names the only three errors that survive the comparison: a coarse base grid, clocks that accumulate the wrong motion, and update noise that does not cancel. No clock must look smooth at each step; only its cumulative effect must be accurate.

\paragraph{Why this result matters.}
The theorem turns an ODE analogy into a checkable approximation guarantee and separates implementation choices from continuous semantics. For any $L_\psi$-Lipschitz readout $\psi$, it also controls $\psi(\bar\theta_h)-\psi(\theta)$ with the bound multiplied by $L_\psi$, so the result transfers to regular predictions and losses computed from the augmented state.

\begin{proposition}[Marginal rate matching is insufficient]
\label{prop:correlated-clock}
There is a one-block NL process with
$\E[a_k\mid\mathcal F_k]=1$ and
$\E[G(\theta_k,X_{k+1})\mid\mathcal F_k]=0$ whose interpolation converges uniformly in probability to $\dot\theta=1$, rather than to the candidate ODE $\dot\theta=0$.
\end{proposition}

\paragraph{Plain-language consequence.}
A gate can open preferentially on state-moving inputs even when the gate and update each look unbiased on their own. Their product then has a nonzero average and changes the trajectory. Learned or data-dependent clocks therefore require joint control of clock--update correlation; matching only firing rate cannot identify the limiting dynamics.

Define the joint drift error, its predictable bias, and centered fluctuation by
\begin{equation}
\label{eq:learned-gate-decomp}
\begin{gathered}
U_{k+1}^{(\ell)}:=a_{\ell,k}(h)G_\ell(\theta_k,X_{k+1})
-c_\ell g_\ell(\theta_k),\\
b_k:=\E[U_{k+1}\mid\mathcal F_k],
\qquad Z_{k+1}:=U_{k+1}-b_k,\\
B_h(T):=
\left(\E\max_{m\le n_h}
\norm{\sum_{k=0}^{m-1}h b_k}^2\right)^{1/2}.
\end{gathered}
\end{equation}

\begin{theorem}[Learned-clock bias--variance criterion]
\label{thm:joint-gate}
Suppose Assumptions~\ref{ass:regularity}--\ref{ass:stability} hold and $\sum_{\ell=1}^L\E[\norm{Z_{k+1}^{(\ell)}}^2\mid\mathcal F_k]\le V_h(T)$.
Its trajectory satisfies
\begin{equation}
\label{eq:joint-gate-bound}
\begin{split}
&\left(\E\sup_{t\le T}
\norm{\bar\theta_h(t)-\theta(t)}^2\right)^{1/2}
\\
&\qquad\le C_T^{\rm joint}
\big(h+B_h(T)+\sqrt{ThV_h(T)}\big).
\end{split}
\end{equation}
The constant uses only the standing bounds. Thus $B_h(T)\to0$ and $hV_h(T)\to0$ give uniform convergence in $L^2$ and in probability.
\end{theorem}

\paragraph{Practical implication.}
Under the two marginal equalities in Proposition~\ref{prop:correlated-clock}, $b_k$ is exactly the conditional clock--update covariance. Thus one must audit the gated product, requiring its accumulated bias $B_h(T)$ and centered variance to vanish at the displayed scales. In the counterexample $b_k=1$, which directly explains the wrong unit drift.

The bias criterion also suggests a repair. Let $\mathcal H_{k+1}:=\sigma(\mathcal F_k,X_{k+1})$ and $G_{\ell,k+1}:=G_\ell(\theta_k,X_{k+1})$. After observing the context, draw a gate $\Gamma_{\ell,k+1}$ with opening probability $p_{\ell,k+1}$.

\begin{corollary}[Debiased learned gates and minimax random-write cost]
\label{cor:safe-gate}
Under the assumptions of Theorem~\ref{thm:joint-gate}, suppose
\[
\begin{aligned}
\Pr(\Gamma_{\ell,k+1}=1\mid\mathcal H_{k+1})
&=p_{\ell,k+1}\ge \underline p_h>0,\\
a_{\ell,k}&=c_\ell\Gamma_{\ell,k+1}/p_{\ell,k+1},\\
\E[G_{\ell,k+1}\mid\mathcal F_k]&=g_\ell(\theta_k),
\qquad \norm{G_{\ell,k+1}}\le M_G.
\end{aligned}
\]
Then its conditional bias is zero, and
\begin{equation}
\label{eq:safe-gate-bound}
\left(\E\sup_{t\le T}
\norm{\bar\theta_h(t)-\theta(t)}^2\right)^{1/2}
\le C_T^{\rm gate}
\left(h+\sqrt{\frac{Th}{\underline p_h}}\right).
\end{equation}
For the scalar unit flow, let a nonnegative random clock satisfy $\E[a_k\mid\mathcal F_k]=1$, put $p_k:=\Pr(a_k>0\mid\mathcal F_k)$, and let $J_h:=\sum_{k<T/h}\E[p_k]$. If $T/h\in\mathbb N$, then
\begin{equation}
\label{eq:bernoulli-sharp-main}
\E\abs{\bar z_h(T)-T}^2
\ge \frac{T^2}{J_h}-Th.
\end{equation}
Equality holds for inverse-weighted Bernoulli clocks with constant probability $p_h=J_hh/T$. Thus the sparse regime $J_h=o(T/h)$ has minimax root-mean-square error $\Theta(T/\sqrt{J_h})$; for $p_h=h^\beta$, this is $\Theta(h^{(1-\beta)/2})$.
\end{corollary}

\paragraph{Plain-language interpretation and design implication.}
Inverse weighting removes selection bias but makes rare writes larger. Every conditionally unbiased random clock is limited to $1/\sqrt J$ error; periodic clocks achieve $1/J$ by balancing cumulative mass instead of being unbiased at each step. Operationally, halving the random clock's root-mean-square error requires four times as many expected writes, while regular spacing needs only twice as many. This does not make random gates useless: context selectivity may justify the cost. It does show that average firing rate alone is not a fair measure of trajectory fidelity. Debiasing also requires positive, known probabilities.

The trajectory-weighted quantity $\eta_h$ may appear to require knowing the trajectory. The next result replaces it by the raw discrepancy $D_h$ from Remark~\ref{rem:clock}.

\begin{theorem}[Exact universal physical-time criterion]
\label{thm:clock-criterion}
Fix $T$ and nonnegative coefficients $c_1,\ldots,c_L$. In deterministic mean field, suppose the drifts are globally $K$-Lipschitz and $\max_\ell\norm{g_\ell(0)}\le B$.
If $D_h(T)\le1$, the recursion is bounded on $[0,T]$ and
\begin{equation}
\label{eq:raw-schedule-bound}
\sup_{t\in[0,T]}\norm{\bar\theta_h(t)-\theta(t)}
\le C_T^{\rm raw}\big(h+D_h(T)\big),
\end{equation}
where $C_T^{\rm raw}$ depends only on $T,L,c,K,B$, and $\norm{\theta_0}$. Conversely, for $g_\ell\equiv v$ with $\norm v=1$ and all other drifts zero,
\begin{equation}
\label{eq:raw-schedule-necessity}
D_{\ell,h}(T)
\le \sup_{t\in[0,T]}\norm{\bar\theta_h(t)-\theta(t)}.
\end{equation}
Thus a schedule family converges to its advertised ODE for every globally Lipschitz drift collection and initial state if and only if $D_h(T)\to0$.
\end{theorem}

\paragraph{Interpretation and significance.}
$D_h$ sums each block's largest cumulative lead or lag. It is sufficient for every smooth coupled system and necessary already for constant motion, so this schedule-only statistic is exact rather than proof slack. A clock may have the correct total number and weight of writes at the end while first running ahead and later falling behind; $D_h$ detects such intermediate errors. That distinction matters because outputs and coupled memories can react before a later cancellation occurs. No ODE solve is needed. The extended version gives the analogous direct criterion for comparing two implementations.

Exact agreement in physical time is stronger than preserving the same computation at a different speed. To separate these notions, let $\tau:[0,T]\to[0,\infty)$ be continuous, nondecreasing, and satisfy $\tau(0)=0$. Define the cumulative clock path and its discrepancy from this common operational time by
\begin{equation}
\label{eq:time-warp-discrepancy}
\begin{aligned}
\mathcal A_{\ell,h}(t_m)&:=\sum_{k=0}^{m-1}h a_{\ell,k}(h),\\
D_h^\tau(T)&:=\sum_{\ell=1}^L\sup_{m\le n_h}
\abs{\mathcal A_{\ell,h}(t_m)-c_\ell\tau(t_m)},\\
\omega_\tau(h)&:=\sup_{\substack{s,t\in[0,T]\\\abs{s-t}\le h}}
\abs{\tau(s)-\tau(t)}.
\end{aligned}
\end{equation}

\begin{theorem}[Exact common-time and orbit criterion]
\label{thm:time-warp}
Under the deterministic globally Lipschitz setting of Theorem~\ref{thm:clock-criterion}, let $y$ solve the advertised ODE~\eqref{eq:ode} in operational time on $[0,\tau(T)]$. If $D_h^\tau(T)\le1$, then
\begin{equation}
\label{eq:time-warp-bound}
\sup_{t\in[0,T]}
\norm{\bar\theta_h(t)-y(\tau(t))}
\le C_T^\tau\big(D_h^\tau(T)+\omega_\tau(h)\big),
\end{equation}
where $C_T^\tau$ depends only on the common regularity bounds and $\tau(T)$. Conversely, constant unit drifts give
\[
\sup_{m\le n_h}
\abs{\mathcal A_{\ell,h}(t_m)-c_\ell\tau(t_m)}
\le
\sup_{t\in[0,T]}\norm{\bar\theta_h(t)-y(\tau(t))}.
\]
Thus a schedule family follows the same ODE under the prescribed common time change $\tau$ for every globally Lipschitz system if and only if $D_h^\tau(T)\to0$.

Moreover, for two scalar unit-drift blocks with $c_1=c_2=1$ and zero initial state, let $\mathcal O:=\{(s,s):s\ge0\}$ be the advertised orbit. Then
\begin{equation}
\label{eq:off-orbit-clock}
\begin{split}
&\sup_{m\le n_h}\operatorname{dist}
\big((\mathcal A_{1,h}(t_m),\mathcal A_{2,h}(t_m)),\mathcal O\big)\\
&\qquad=\frac{1}{\sqrt2}\sup_{m\le n_h}
\abs{\mathcal A_{1,h}(t_m)-\mathcal A_{2,h}(t_m)}.
\end{split}
\end{equation}
Hence persistent relative lag between blocks changes even the state-space orbit and cannot be explained by any common time reparameterization.
\end{theorem}

\paragraph{Interpretation.}
If every block's cumulative clock speeds up, slows down, or pauses by the same amount, the model traces the same ODE curve at a different speed. An observer who ignores timestamps sees the same ordered states, but a deadline-sensitive readout need not see the same answer. If the blocks accumulate different amounts of internal time, even the ordered states can change because the blocks interact while one is ahead. Theorem~\ref{thm:time-warp} makes that distinction exact: $\tau(t)=t$ recovers physical-time consistency, a shared nonidentity $\tau$ preserves only the orbit, and relative clock mismatch is genuine semantic drift. This formalizes when a gate warps time rather than changes the computation.

\subsection{Sparse Periodic Updates and Their Limits}

Suppose level $\ell$ writes once every $q_\ell(h)$ micro-steps. Multiplying that write by $q_\ell(h)$ preserves its average drift:
\begin{equation}
\label{eq:periodic-clock}
a_{\ell,k}(h)
=q_\ell(h)c_\ell
\one\{k\equiv r_\ell(h)\!\!\!\pmod{q_\ell(h)}\}.
\end{equation}
The relevant scale is the longest physical time between writes,
\[
\rho_h:=h\max_{1\le\ell\le L}q_\ell(h),
\]
not the number of skipped micro-steps by itself.

\begin{theorem}[Sharp periodic realization law]
\label{thm:sparse-periodic}
The following statements hold.
\begin{enumerate}
\item Suppose \eqref{eq:periodic-clock}, Assumptions~\ref{ass:regularity}--\ref{ass:stability}, and $N_h(T)=0$ hold. If $\rho_h\le1$, then a constant $C_T^{\rm per}>0$, independent of the periods, satisfies
\begin{equation}
\label{eq:periodic-trajectory-bound}
\sup_{t\in[0,T]}\norm{\bar\theta_h(t)-\theta(t)}
\le C_T^{\rm per}(h+\rho_h).
\end{equation}

\item Conversely, consider any globally Lipschitz augmented Neural ODE $\dot z^{(\ell)}=f_\ell(z)$. For any periods and residues, define
\[
z_{k+1}^{(\ell)}
=z_k^{(\ell)}
+h q_\ell(h)\one\{k\equiv r_\ell(h)\!\!\!\pmod{q_\ell(h)}\}f_\ell(z_k).
\]
If $\rho_h\to0$, its piecewise-constant interpolation satisfies
\begin{equation}
\label{eq:backward-bound}
\sup_{t\in[0,T]}\norm{\bar z_h(t)-z(t)}
\le C_T'(h+\rho_h).
\end{equation}

\item The condition $\rho_h\to0$ is also necessary for universal consistency. Indeed, let every block of the globally Lipschitz ODE have a constant unit drift. Then every realization in item 2 obeys
\begin{equation}
\label{eq:periodic-lower-bound}
\sup_{t\in[0,T]}\norm{\bar z_h(t)-z(t)}
\ge \frac{T\rho_h}{2(T+2\rho_h)}.
\end{equation}
Consequently, a periodic clock family realizes every globally Lipschitz augmented ODE if and only if its longest physical gap vanishes.

\item For a common period $q(h)=\lceil h^{-\beta}\rceil$, $\beta\in(0,1)$, each block is active on a $\Theta(h^\beta)$ fraction of micro-steps and
\begin{equation}
\label{eq:density-accuracy}
\sup_{t\in[0,T]}\norm{\bar z_h(t)-z(t)}
=O(h^{1-\beta}).
\end{equation}
The constant-drift example in item 3 has matching error $\Omega(h^{1-\beta})$, so this density--accuracy exponent is worst-case sharp.
\end{enumerate}
\end{theorem}

\paragraph{Interpretation.}
A block may sleep for $q-1$ micro-steps and then take one $q$-times larger step. The resulting path has a staircase shape, but the staircase disappears exactly when the elapsed time between writes, $hq$, goes to zero. Choosing $q(h)=\lceil h^{-1/2}\rceil$, for example, makes both the active fraction and the worst-case error scale as $\Theta(\sqrt h)$. More aggressive skipping saves writes but approaches the target trajectory more slowly.

Crucially, the number $q$ of skipped micro-steps may diverge. Sparse updates remain valid when the micro-grid becomes fine quickly enough that the actual duration of each silent interval still shrinks. A fixed-duration silence does not disappear in continuous time and therefore cannot preserve every smooth flow.

The density exponent still measures work relative to an increasingly fine micro-grid. The following equivalent statement gives an absolute update budget.

\begin{corollary}[Worst-case write complexity]
\label{cor:write-complexity}
Fix $T$ and any class of globally Lipschitz augmented ODEs with common bounds on the number of blocks, initial norm, Lipschitz constant, and drift at the origin. Periodic realizations achieve uniform error at most $\epsilon$ over this class using $O(T/\epsilon)$ writes per block, with a class- and horizon-dependent constant. Conversely, any piecewise-constant scalar trajectory with at most $J$ writes satisfies, for $z(t)=t$,
\begin{equation}
\label{eq:write-lower-bound}
\sup_{t\in[0,T]}\abs{\bar z(t)-t}
\ge \frac{T}{2(J+1)}.
\end{equation}
Thus, for any such class containing the unit-speed scalar flow, the minimax held-state write complexity is $\Theta(1/\epsilon)$ at fixed $T$, with the lower bound retaining the explicit factor $T$.
\end{corollary}

\paragraph{Significance and design implications.}
Regular timing achieves $1/J$ error, whereas Corollary~\ref{cor:safe-gate} proves the minimax $1/\sqrt J$ rate for unbiased random clocks. Halving error therefore doubles regular writes but quadruples random writes. The extended version gives further stochastic and fast-level extensions.
%
\section{Discussion and Limitations}
\label{sec:discussion}

\paragraph{Discussion.}
The augmented ODE is a common behavioral object for NL implementations, while cumulative clocks distinguish physical-time preservation, orbit preservation, and changed computation. Learned gates require joint control: inverse-probability clocking removes bias, but unbiased random timing has minimax $\Theta(1/\sqrt J)$ error versus $\Theta(1/J)$ for regular clocks. Every globally Lipschitz augmented flow admits vanishing-density periodic realizations, so the ODE specifies behavior rather than one implementation.

\paragraph{Limitations.}
The theory assumes small Lipschitz updates, stable finite-horizon paths, and vanishing clock/noise errors. Debiasing needs known positive probabilities and may erase savings. Interpolation can improve held-state bounds, and asymptotic sparsity need not yield hardware speedups. The results establish semantics for NL's smooth core, not production HOPE/CMS accuracy or efficiency.

\begin{small}
\bibliography{reference}
\end{small}

\clearpage
\appendix
\setcounter{equation}{0}
\setcounter{figure}{0}
\renewcommand{\theequation}{S\arabic{equation}}
\renewcommand{\thefigure}{S\arabic{figure}}
\section*{Appendices}
\section{Additional Results}
\label{app:additional-results}

The main paper focuses on forward ODE consistency and the sharp sparse-periodic realization law. This section records secondary consequences and extensions used to delineate the broader theorem boundary.

\subsection{Stochastic, Random, and Data-Dependent Updates}

\begin{proposition}[Unbiased random clocks satisfy averaging]
\label{prop:random-clock}
Assume Assumptions~\ref{ass:regularity}--\ref{ass:stability}. Suppose $A_k$ is $\mathcal{F}_{k+1}$-measurable, the clock coefficients satisfy
\[
\E\!\left[a_{\ell,k}(h)\mid\mathcal{F}_k\right]=c_\ell
\qquad \forall\,\ell,k,
\]
and suppose there are deterministic $v_{\ell,h}(T)$ such that
\[
\E\!\left[(a_{\ell,k}(h)-c_\ell)^2\mid\mathcal{F}_k\right]
\le v_{\ell,h}(T).
\]
Then
\[
\E[\eta_h(T)^2]
\le4ThM_g^2\sum_{\ell=1}^L v_{\ell,h}(T).
\]
In particular, $h\sum_\ell v_{\ell,h}(T)\to0$ implies $\eta_h(T)\to0$ in $L^2$ and in probability.
\end{proposition}

\paragraph{Interpretation.}
Independent random skipping is compatible with the same ODE when it preserves the mean clock and its fluctuations do not grow too quickly. For a Bernoulli clock with firing probability $p_{\ell,h}$ and amplification $c_\ell/p_{\ell,h}$, it is enough that $h\sum_\ell c_\ell^2/p_{\ell,h}\to0$. The probability may vanish, but very rare writes carry a larger sampling penalty.

\paragraph{Relation to the main result.}
This proposition permits general unbiased random clocks selected before the current update. Corollary~\ref{cor:safe-gate} handles context-dependent selection by inverse-probability correction and gives a minimax lower bound over all conditionally unbiased random clocks. Periodic schedules evade the square-root penalty by balancing cumulative mass deterministically.

\subsection{Direct Comparison of Two Implementations}

For two deterministic schedules $a$ and $\widetilde a$, define
\[
\begin{aligned}
E_{\ell,h}(T)&:=\sup_{m\le\lfloor T/h\rfloor}
\abs{\sum_{k=0}^{m-1}h(a_{\ell,k}-\widetilde a_{\ell,k})},\\
E_h(T)&:=\sum_{\ell=1}^L E_{\ell,h}(T).
\end{aligned}
\]

\begin{proposition}[Direct pairwise clock equivalence]
\label{prop:pairwise-clock}
Under the deterministic globally Lipschitz setting of Theorem~\ref{thm:clock-criterion}, let $\bar\theta_h^a$ and $\bar\theta_h^{\widetilde a}$ use the same drifts and initial state. If their cumulative clock masses satisfy $A_h(T)+\widetilde A_h(T)\le\overline A$, then
\begin{equation}
\label{eq:pairwise-clock-bound}
\sup_{t\in[0,T]}\norm{\bar\theta_h^a(t)-\bar\theta_h^{\widetilde a}(t)}
\le C_{\overline A}^{\rm pair}E_h(T),
\end{equation}
where the constant depends only on the common bounds. Constant unit drift gives the reverse bound with $E_{\ell,h}(T)$ on the left. Hence bounded-mass schedule families are equivalent for every globally Lipschitz system if and only if $E_h(T)\to0$.
\end{proposition}

\paragraph{Interpretation.}
Two clocks may disagree at every micro-step yet implement the same behavior if their cumulative difference vanishes. This compares implementations directly, without first identifying or solving an intermediate ODE.

\subsection{Fast-Level Elimination}
\label{sec:fast-level}

The consistency theorem also permits model reduction when one level is much faster than another. Consider two blocks $\theta=(x,y)$ with coefficients $c_x=1/\varepsilon$ and $c_y=1$, so that
\[
\begin{aligned}
\dot x^\varepsilon(t)
&=\varepsilon^{-1}g_x(x^\varepsilon(t),y^\varepsilon(t)),\\
\dot y^\varepsilon(t)
&=g_y(x^\varepsilon(t),y^\varepsilon(t)).
\end{aligned}
\]
Assume there is a $C^1$ map $\phi$ with $\norm{D\phi}\le L_\phi$ such that $g_x(\phi(y),y)=0$, and assume the fast level is one-sided contractive:
\[
\big\langle x-\phi(y),g_x(x,y)\big\rangle
\le-\lambda\norm{x-\phi(y)}^2,
\qquad \lambda>0.
\]
Let $\bar y$ solve
\begin{equation}
\label{eq:reduced-slow-ode}
\dot{\bar y}(t)=g_y(\phi(\bar y(t)),\bar y(t)),
\qquad
\bar y(0)=y_0.
\end{equation}

\begin{theorem}[Fast-level elimination]
\label{thm:slow-fast}
Assume the above conditions hold on $\mathcal{K}$, $g_y$ is bounded by $M_y$ and Lipschitz with constant $L_y$, and both $(x^\varepsilon(t),y^\varepsilon(t))$ and $(\phi(\bar y(t)),\bar y(t))$ remain in $\mathcal{K}$ on $[0,T]$. Let $\bar\theta_h=(\bar x_h,\bar y_h)$ be an NL interpolation satisfying Theorem~\ref{thm:forward} with ODE solution $(x^\varepsilon,y^\varepsilon)$, and write
\[
\delta_h^\varepsilon(T):=
\sup_{t\in[0,T]}
\norm{\bar\theta_h(t)-(x^\varepsilon(t),y^\varepsilon(t))}.
\]
If $r_0:=\norm{x_0-\phi(y_0)}$ and
\[
B_\varepsilon(T):=
\exp\!\big(L_y(1+L_\phi)T\big)
L_y\left(\frac{\varepsilon r_0}{\lambda}
+\frac{\varepsilon L_\phi M_yT}{\lambda}\right),
\]
then
\begin{align}
\sup_{t\in[0,T]}\norm{\bar y_h(t)-\bar y(t)}
&\le \delta_h^\varepsilon(T)+B_\varepsilon(T),
\label{eq:slow-reduction-bound}\\
\sup_{t\in[\tau,T]}\norm{\bar x_h(t)-\phi(\bar y(t))}
&\le \delta_h^\varepsilon(T)
+e^{-\lambda\tau/\varepsilon}r_0 \notag\\
&\quad+\frac{\varepsilon L_\phi M_y}{\lambda}
+L_\phi B_\varepsilon(T)
\label{eq:fast-manifold-bound}
\end{align}
for every $\tau\in[0,T]$. Consequently, after the fast transient, the discrete NL process follows the reduced slow ODE up to the consistency error and an $O(\varepsilon)$ reduction error.
\end{theorem}

\paragraph{Interpretation.}
The fast block forgets its initial mismatch in $O(\varepsilon)$ time and then stays close to its equilibrium response $\phi(y)$. After that short boundary layer, the slow block can be simulated without explicitly retaining the fast dynamics, up to NL consistency error plus $O(\varepsilon)$. The two limits play different roles: $h$ controls the discrete-to-continuous approximation, while $\varepsilon$ controls the fast-state reduction.

\section{Detailed Proofs}
\label{app:proofs}

Write the full vector field as $F(\theta):=\big(c_1g_1(\theta),\ldots,c_Lg_L(\theta)\big)$.
On the compact set $\mathcal{K}$, Assumption~\ref{ass:regularity} implies the following convenient upper bounds under the product Euclidean norm:
\[
\norm{F(\theta)-F(\theta')} \le L_F \norm{\theta-\theta'},
\qquad
\norm{F(\theta)} \le B_F,
\]
Here $L_F:=L_g\sum_{\ell=1}^L c_\ell$ and $B_F:=M_g\sum_{\ell=1}^L c_\ell$.

\subsection{Proof of Theorem~\ref{thm:forward}}

Let $t_m=mh$ and define $e_m:=\theta_m-\theta(t_m)$ for $0\le m\le\lfloor T/h\rfloor$.
Summing \eqref{eq:nl-decomp} from $k=0$ to $m-1$ yields
\begin{equation}
\label{eq:disc-sum}
\theta_m
=
\theta_0
+ \sum_{k=0}^{m-1} h F(\theta_k)
+ R_{h,m}
+ M_{h,m},
\end{equation}
where $R_{h,m}$ and $M_{h,m}$ were defined in \eqref{eq:clock-error} and \eqref{eq:noise-error}.

The ODE solution satisfies
\begin{equation}
\label{eq:ode-sum}
\theta(t_m)
=
\theta_0
+ \sum_{k=0}^{m-1}\int_{t_k}^{t_{k+1}} F(\theta(s))\, ds.
\end{equation}
Subtracting \eqref{eq:ode-sum} from \eqref{eq:disc-sum} gives
\begin{align}
e_m
&=
\sum_{k=0}^{m-1} h \big(F(\theta_k)-F(\theta(t_k))\big)
+ R_{h,m}
+ M_{h,m} \notag\\
&\quad
+ \sum_{k=0}^{m-1}
\left(
h F(\theta(t_k))
- \int_{t_k}^{t_{k+1}} F(\theta(s))\, ds
\right).
\label{eq:error-decomp}
\end{align}

The first term is controlled by Lipschitz continuity:
\[
\norm{\sum_{k=0}^{m-1} h \big(F(\theta_k)-F(\theta(t_k))\big)}
\le
L_F h \sum_{k=0}^{m-1}\norm{e_k}.
\]
For the last term, use the fundamental theorem of calculus and the bound on $\dot\theta$:
\[
\norm{\theta(s)-\theta(t_k)}
\le
\int_{t_k}^s \norm{\dot\theta(u)}\, du
\le
B_F (s-t_k)
\le
B_F h.
\]
Hence $\norm{F(\theta(s))-F(\theta(t_k))}\le L_FB_Fh$, and therefore
\begin{align}
&\norm{
\sum_{k=0}^{m-1}
\left(
h F(\theta(t_k))
- \int_{t_k}^{t_{k+1}} F(\theta(s))\, ds
\right)}
\notag\\
&\qquad\le
\sum_{k=0}^{m-1}
\int_{t_k}^{t_{k+1}}
L_F B_F h \, ds
\le
L_F B_F T h.
\label{eq:trunc-bound}
\end{align}

Combining \eqref{eq:error-decomp}, \eqref{eq:trunc-bound}, and the definitions of $\eta_h(T)$ and $N_h(T)$ gives
\[
\norm{e_m}
\le
L_F h \sum_{k=0}^{m-1}\norm{e_k}
+ \eta_h(T)
+ N_h(T)
+ L_F B_F T h.
\]
By the discrete Gr\"onwall inequality,
\begin{equation}
\label{eq:grid-bound}
\max_{0\le m\le \lfloor T/h\rfloor}
\norm{e_m}
\le
\big(\eta_h(T)+N_h(T)+L_F B_F T h\big)e^{L_F T}.
\end{equation}

It remains to pass from grid points to continuous time. For $t\in[t_m,t_{m+1})$,
\[
\norm{\bar\theta_h(t)-\theta(t)}
\le
\norm{\theta_m-\theta(t_m)}
+ \norm{\theta(t_m)-\theta(t)}.
\]
The second term is at most $B_F h$. Together with \eqref{eq:grid-bound}, this yields
\[
\begin{aligned}
\sup_{t\in[0,T]}
\norm{\bar\theta_h(t)-\theta(t)}
&\le
e^{L_F T}
\big(\eta_h(T)+N_h(T)\\
&\quad +L_F B_F T h\big)+B_F h,
\end{aligned}
\]
which is of the form \eqref{eq:forward-bound}. This proves the theorem.

\subsection{Clock-Only Verification of Remark~\ref{rem:clock}}

For a fixed level, put $n_h=\lfloor T/h\rfloor$ and let
\[
\begin{aligned}
S_{\ell,m}&:=\sum_{k=0}^{m-1}h(a_{\ell,k}(h)-c_\ell),\\
D_{\ell,h}(T)&:=\sup_{m\le n_h}\abs{S_{\ell,m}}.
\end{aligned}
\]
Summation by parts with $u_k=g_\ell(\theta_k)$ gives
\[
R_{h,m}^{(\ell)}
=S_{\ell,m}u_{m-1}
+\sum_{k=0}^{m-2}S_{\ell,k+1}(u_k-u_{k+1}).
\]
Consequently, Assumption~\ref{ass:regularity} implies
\[
\norm{R_{h,m}^{(\ell)}}
\le D_{\ell,h}(T)\left(
M_g+L_g\sum_{k<\lfloor T/h\rfloor}\norm{\theta_{k+1}-\theta_k}
\right).
\]
In deterministic mean field, Definition~\ref{def:nl} and clock nonnegativity give $\sum_{k<n_h}\norm{\theta_{k+1}-\theta_k}\le M_gA_h(T)$.
Summing over levels proves \eqref{eq:raw-clock-test}. Moreover, if
$S_{\ell,n_h}=\sum_{k<n_h}h(a_{\ell,k}-c_\ell)$, then clock nonnegativity gives
\[
\begin{aligned}
A_h(T)
&=\sum_{\ell=1}^L\big(c_\ell n_hh+S_{\ell,n_h}\big)\\
&\le T\sum_{\ell=1}^Lc_\ell+D_h(T).
\end{aligned}
\]
This proves both claims in Remark~\ref{rem:clock}.

\subsection{Proof of Theorem~\ref{thm:clock-criterion}}

Let $C_c:=\sum_{\ell=1}^Lc_\ell$ and
$b_k:=h\sum_{\ell=1}^La_{\ell,k}(h)$. If $D_h(T)\le1$, the clock-mass bound in Remark~\ref{rem:clock} gives
\[
\sum_{k<\lfloor T/h\rfloor}b_k=A_h(T)\le TC_c+1=:\overline A_c.
\]
Global Lipschitz continuity gives
$\norm{g_\ell(\theta)}\le B+K\norm\theta$, so the deterministic recursion obeys
\[
\norm{\theta_{k+1}}
\le (1+Kb_k)\norm{\theta_k}+Bb_k.
\]
The weighted discrete Gr\"onwall inequality therefore yields
\begin{equation}
\label{eq:universal-stability}
\max_{k\le\lfloor T/h\rfloor}\norm{\theta_k}
\le \big(\norm{\theta_0}+B\overline A_c\big)e^{K\overline A_c}.
\end{equation}
The ODE has an analogous bound with clock mass $TC_c$. Hence one compact ball contains both trajectories, and on this ball every drift is bounded by a constant $M$ depending only on the quantities listed in the theorem. Applying \eqref{eq:raw-clock-test} on that ball gives
\[
\eta_h(T)\le D_h(T)M(1+K\overline A_c).
\]
Theorem~\ref{thm:forward}, with $N_h(T)=0$, proves \eqref{eq:raw-schedule-bound} after fixed factors are absorbed into $C_T^{\rm raw}$.

For necessity, fix $\ell$, take $g_\ell\equiv v$ with $\norm v=1$, and set every other drift to zero. At $t_m=mh$,
\[
\theta_m^{(\ell)}-\theta^{(\ell)}(t_m)
=\left(\sum_{k=0}^{m-1}h(a_{\ell,k}(h)-c_\ell)\right)v.
\]
Maximizing over $m$ proves \eqref{eq:raw-schedule-necessity}. Thus $D_h\to0$ is sufficient for every globally Lipschitz system, while universal consistency forces every $D_{\ell,h}\to0$ and hence their finite sum $D_h\to0$.

\subsection{Proof of Proposition~\ref{prop:pairwise-clock}}

For the direct comparison, let
$e_m:=\theta_m^a-\theta_m^{\widetilde a}$ and suppose
$A_h(T)+\widetilde A_h(T)\le\overline A$. Applying the argument in \eqref{eq:universal-stability} to each trajectory gives a common state bound and therefore a common drift bound $M_{\overline A}$. Subtracting the recursions yields
\begin{align*}
e_m={}&\sum_{k=0}^{m-1}h
\big(a_{\ell,k}[g_\ell(\theta_k^a)-g_\ell(\theta_k^{\widetilde a})]\big)_{\ell=1}^L+Q_m,\\
Q_m^{(\ell)}:={}&\sum_{k=0}^{m-1}h
(a_{\ell,k}-\widetilde a_{\ell,k})g_\ell(\theta_k^{\widetilde a}).
\end{align*}
Summation by parts, exactly as in the proof of Remark~\ref{rem:clock}, gives
\[
\max_{m\le\lfloor T/h\rfloor}\norm{Q_m}
\le M_{\overline A}(1+K\overline A)E_h(T).
\]
Moreover, with $b_k^a=h\sum_\ell a_{\ell,k}$,
\[
\norm{e_m}
\le K\sum_{k=0}^{m-1}b_k^a\norm{e_k}
+M_{\overline A}(1+K\overline A)E_h(T).
\]
Weighted discrete Gr\"onwall and $\sum_kb_k^a\le\overline A$ prove \eqref{eq:pairwise-clock-bound}, with
$C_{\overline A}^{\rm pair}=M_{\overline A}(1+K\overline A)e^{K\overline A}$.

Finally, for the same constant-drift system used above,
\[
\theta_m^{a,(\ell)}-\theta_m^{\widetilde a,(\ell)}
=\left(\sum_{k=0}^{m-1}h(a_{\ell,k}-\widetilde a_{\ell,k})\right)v.
\]
The maximum over $m$ is $E_{\ell,h}(T)$, proving the reverse bound. The upper and lower implications establish the pairwise if-and-only-if statement.

\subsection{Proof of Theorem~\ref{thm:time-warp}}

Put $\Delta_k^\tau:=\tau(t_{k+1})-\tau(t_k)$ and introduce the common-time reference schedule
\[
\widetilde a_{\ell,k}:=\frac{c_\ell\Delta_k^\tau}{h}.
\]
It is nonnegative because $\tau$ is nondecreasing, and its recursion can be written in stacked form as
\begin{equation}
\label{eq:operational-euler}
\widetilde\theta_{k+1}
=\widetilde\theta_k+\Delta_k^\tau F(\widetilde\theta_k),
\qquad
F(\theta):=(c_\ell g_\ell(\theta))_{\ell=1}^L.
\end{equation}
The pairwise cumulative discrepancy between $a$ and $\widetilde a$ is exactly $D_h^\tau(T)$. Moreover, the reference schedule has total mass at most $\tau(T)\sum_\ell c_\ell$, while
\[
A_h(T)\le \tau(T)\sum_{\ell=1}^Lc_\ell+D_h^\tau(T).
\]
Thus $D_h^\tau(T)\le1$ supplies the uniform mass bound required by Proposition~\ref{prop:pairwise-clock}, which gives
\begin{equation}
\label{eq:actual-reference-warp}
\sup_{t\in[0,T]}
\norm{\bar\theta_h(t)-\bar{\widetilde\theta}_h(t)}
\le C_1D_h^\tau(T).
\end{equation}

It remains to identify the limit of the reference recursion. Let $s_k:=\tau(t_k)$ and let $y$ solve $y'=F(y)$ in operational time. Equation~\eqref{eq:operational-euler} is explicit Euler on the nonuniform grid $0=s_0\le s_1\le\cdots$. Global Lipschitz continuity and the bounded total operational time $\tau(T)$ give uniform bounds on both $y$ and the reference iterates. On the resulting ball, write $L_F$ and $M_F$ for a Lipschitz constant and drift bound. The one-step truncation error satisfies
\[
\begin{aligned}
&\norm{y(s_{k+1})-y(s_k)-\Delta_k^\tau F(y(s_k))}\\
&\qquad\le
\int_{s_k}^{s_{k+1}}
L_F\norm{y(u)-y(s_k)}\,du
\le \frac{L_FM_F}{2}(\Delta_k^\tau)^2.
\end{aligned}
\]
Weighted discrete Gronwall therefore yields
\begin{align}
\max_{m\le n_h}
\norm{\widetilde\theta_m-y(s_m)}
&\le C_2\sum_{k<n_h}(\Delta_k^\tau)^2 \notag\\
&\le C_2\tau(T)\max_{k<n_h}\Delta_k^\tau \notag\\
&\le C_2\tau(T)\omega_\tau(h).
\label{eq:nonuniform-euler-warp}
\end{align}
For $t\in[t_m,t_{m+1})$, the target moves by at most $M_F\omega_\tau(h)$ between $y(\tau(t_m))$ and $y(\tau(t))$. Combining this observation with \eqref{eq:actual-reference-warp} and \eqref{eq:nonuniform-euler-warp} proves \eqref{eq:time-warp-bound}.

For necessity, activate only block $\ell$ and set $g_\ell\equiv v$ for a unit vector $v$. At every grid point,
\[
\theta_m^{(\ell)}-y^{(\ell)}(\tau(t_m))
=\big(\mathcal A_{\ell,h}(t_m)-c_\ell\tau(t_m)\big)v.
\]
Taking the maximum proves the reverse inequality in the corollary. Since $\tau$ is continuous, $\omega_\tau(h)\to0$; the upper and lower bounds give the claimed if-and-only-if criterion.

Finally, in the two-block unit-drift system the gridpoint state is $(\mathcal A_{1,h}(t_m),\mathcal A_{2,h}(t_m))$. Both coordinates are nonnegative, so its Euclidean projection onto the advertised orbit $\{(s,s):s\ge0\}$ is obtained at $s=(\mathcal A_{1,h}(t_m)+\mathcal A_{2,h}(t_m))/2$. The projection distance is $\abs{\mathcal A_{1,h}(t_m)-\mathcal A_{2,h}(t_m)}/\sqrt2$. Maximizing over $m$ proves \eqref{eq:off-orbit-clock}.

\subsection{Proof of Theorem~\ref{thm:joint-gate}}

Define the vector martingale
$\mathcal Z_m:=\sum_{k=0}^{m-1}hZ_{k+1}$ and the predictable bias sum $\mathcal B_m:=\sum_{k=0}^{m-1}h b_k$. Orthogonality of martingale differences in $L^2$, the product norm, and the conditional moment bound give
\[
\E\norm{\mathcal Z_{\lfloor T/h\rfloor}}^2
=h^2\sum_{k<\lfloor T/h\rfloor}\E\norm{Z_{k+1}}^2
\le ThV_h(T).
\]
Doob's maximal inequality therefore yields
\begin{equation}
\label{eq:joint-martingale-max}
\E\max_{m\le\lfloor T/h\rfloor}\norm{\mathcal Z_m}^2
\le4ThV_h(T).
\end{equation}
The recursion can be written directly as
\[
\theta_m=\theta_0+\sum_{k=0}^{m-1}hF(\theta_k)
+\mathcal B_m+\mathcal Z_m.
\]
Repeating the proof of Theorem~\ref{thm:forward}, with $R_{h,m}+M_{h,m}$ replaced by $\mathcal B_m+\mathcal Z_m$, gives the pathwise bound
\[
\begin{aligned}
\sup_{t\in[0,T]}\norm{\bar\theta_h(t)-\theta(t)}
&\le C_T\left(h+\max_{m\le\lfloor T/h\rfloor}\norm{\mathcal B_m}\right.\\
&\qquad\left.
+\max_{m\le\lfloor T/h\rfloor}\norm{\mathcal Z_m}\right).
\end{aligned}
\]
Taking $L^2$ norms, using the definition of $B_h(T)$, and applying \eqref{eq:joint-martingale-max} proves \eqref{eq:joint-gate-bound}.

\subsection{Proof of Corollary~\ref{cor:safe-gate}}

Because $G_\ell(\theta_k,X_{k+1})$ and $p_{\ell,k+1}$ are $\mathcal H_{k+1}$-measurable,
\begin{align*}
&\E\!\left[
\frac{c_\ell\Gamma_{\ell,k+1}}{p_{\ell,k+1}}
G_\ell(\theta_k,X_{k+1})
\,\middle|\,\mathcal F_k\right]\\
&\quad=c_\ell\E\!\left[
\E\!\left[\frac{\Gamma_{\ell,k+1}}{p_{\ell,k+1}}
\,\middle|\,\mathcal H_{k+1}\right]
G_\ell(\theta_k,X_{k+1})
\,\middle|\,\mathcal F_k\right]\\
&\quad=c_\ell g_\ell(\theta_k).
\end{align*}
Hence $b_k=0$. Conditional variance is bounded by conditional second moment, so
\begin{align*}
\E[\norm{Z_{k+1}^{(\ell)}}^2\mid\mathcal F_k]
&\le c_\ell^2\E\!\left[
\frac{\norm{G_\ell(\theta_k,X_{k+1})}^2}{p_{\ell,k+1}}
\,\middle|\,\mathcal F_k\right]\\
&\le \frac{c_\ell^2M_G^2}{\underline p_h}.
\end{align*}
Theorem~\ref{thm:joint-gate} with
$V_h(T)=M_G^2\sum_\ell c_\ell^2/\underline p_h$
proves \eqref{eq:safe-gate-bound} after fixed factors are absorbed into the constant.

For the scalar claim, put $n:=T/h$ and $I_{k+1}:=\one\{a_k>0\}$. The centered clock increments $a_k-1$ are martingale differences, so orthogonality gives
\begin{equation}
\label{eq:random-clock-mse-proof}
\E\abs{\bar z_h(T)-T}^2
=h^2\sum_{k=0}^{n-1}\E[(a_k-1)^2].
\end{equation}
Conditional Cauchy--Schwarz and nonnegativity yield
\[
1=\E[I_{k+1}a_k\mid\mathcal F_k]^2
\le p_k\E[a_k^2\mid\mathcal F_k].
\]
Because the conditional mean of $a_k$ is one,
\[
\E[(a_k-1)^2\mid\mathcal F_k]
\ge p_k^{-1}-1.
\]
Moreover, Cauchy--Schwarz followed by Jensen's inequality gives
\[
\sum_{k=0}^{n-1}\E[p_k^{-1}]
\ge \E\!\left[\frac{n^2}{\sum_{k=0}^{n-1}p_k}\right]
\ge \frac{n^2}{J_h}.
\]
Substitution into \eqref{eq:random-clock-mse-proof} proves
\[
\E\abs{\bar z_h(T)-T}^2
\ge h^2\left(\frac{n^2}{J_h}-n\right)
=\frac{T^2}{J_h}-Th,
\]
which is \eqref{eq:bernoulli-sharp-main}. For constant $p_h=J_h/n$ and $a_k=\Gamma_{k+1}/p_h$ with Bernoulli $\Gamma_{k+1}$, every displayed inequality is an equality. If $J_h=o(n)$, the lower bound and this construction have root-mean-square order $T/\sqrt{J_h}$. Taking $p_h=h^\beta$ gives the claimed exponent.

\subsection{Proof of Proposition~\ref{prop:correlated-clock}}

Take i.i.d. Rademacher variables $\{X_k\}$. Define
$G(\theta,X)=X$ and the fresh clock
$a_k=2\one\{X_{k+1}=1\}$. Then
$g(\theta)=0$, $\E[a_k\mid\mathcal F_k]=1$, and
$\E[G(\theta_k,X_{k+1})\mid\mathcal F_k]=0$. However, $a_kG(\theta_k,X_{k+1})=2\one\{X_{k+1}=1\}$, so $\theta_m=\theta_0+2h\sum_{k=0}^{m-1}\one\{X_{k+1}=1\}$ at grid points.
The centered increments
$2h(\one\{X_{k+1}=1\}-1/2)$ form a martingale, and Doob's inequality gives
\[
\E\max_{m\le\lfloor T/h\rfloor}
\abs{2h\sum_{k=0}^{m-1}(\one\{X_{k+1}=1\}-1/2)}^2
\le 4Th.
\]
Accounting for the final partial grid interval therefore shows
$\sup_{t\le T}\abs{\bar\theta_h(t)-(\theta_0+t)}\to0$ in $L^2$, hence in probability. The candidate drift obtained by separately averaging $a_k$ and $G$ is instead zero. Equivalently, the accumulated noise process converges to $t$, so $N_h(T)\to T$ rather than vanishing.

\subsection{Proof of Proposition~\ref{prop:random-clock}}

Let $n_h=\lfloor T/h\rfloor$ and define the martingale increments
\[
\Delta_{k+1}
:=
h\big((a_{\ell,k}(h)-c_\ell)g_\ell(\theta_k)\big)_{\ell=1}^L.
\]
Because $\theta_k$ is $\mathcal{F}_k$-measurable and
$\E[a_{\ell,k}(h)-c_\ell\mid\mathcal{F}_k]=0$, we have
$\E[\Delta_{k+1}\mid\mathcal{F}_k]=0$. Moreover, the conditional variance bound and Assumption~\ref{ass:regularity} imply
\[
\E[\norm{\Delta_{k+1}}^2\mid\mathcal{F}_k]
\le h^2M_g^2\sum_{\ell=1}^L v_{\ell,h}(T).
\]
The partial sums of these increments are exactly $R_{h,m}$. Orthogonality of martingale differences in $L^2$ gives
\[
\E\norm{R_{h,n_h}}^2
\le
\sum_{k=0}^{n_h-1}\E\norm{\Delta_{k+1}}^2
\le
T h M_g^2\sum_{\ell=1}^L v_{\ell,h}(T).
\]
Doob's maximal inequality therefore yields
\[
\begin{aligned}
\E\!\left[\eta_h(T)^2\right]
&=
\E\max_{0\le m\le n_h}\norm{R_{h,m}}^2\\
&\le
4\E\norm{R_{h,n_h}}^2
\le
4T h M_g^2\sum_{\ell=1}^L v_{\ell,h}(T).
\end{aligned}
\]
The final condition makes the right-hand side vanish, proving $L^2$ convergence and hence convergence in probability.

\subsection{Proof of Theorem~\ref{thm:sparse-periodic}: Periodic Upper Bound}

Assume the deterministic mean-field setting, so $M_{h,m}=0$. For each level $\ell$, abbreviate $q_\ell=q_\ell(h)$ and $r_\ell=r_\ell(h)$, and define
\[
b_{\ell,k} := q_\ell \one\{k\equiv r_\ell \!\!\!\pmod{q_\ell}\} - 1,
\qquad
S_{\ell,m} := \sum_{k=0}^{m-1} b_{\ell,k}.
\]
Because $b_{\ell,k}$ is periodic with mean zero over each block of length $q_\ell$, one has
\begin{equation}
\label{eq:partial-sum-bound}
\abs{S_{\ell,m}} \le q_\ell
\qquad \forall\,m\ge 0.
\end{equation}
The level-$\ell$ contribution to $R_{h,m}$ is
\[
R_{h,m}^{(\ell)}
=
h c_\ell \sum_{k=0}^{m-1} b_{\ell,k} g_\ell(\theta_k).
\]
Summation by parts yields
\[
\sum_{k=0}^{m-1} b_{\ell,k} u_k
=
S_{\ell,m}u_{m-1}
+ \sum_{k=0}^{m-2} S_{\ell,k+1}(u_k-u_{k+1}),
\]
valid for any sequence $\{u_k\}$. Taking $u_k=g_\ell(\theta_k)$ and using \eqref{eq:partial-sum-bound},
\begin{align}
\norm{R_{h,m}^{(\ell)}}
&\le
h c_\ell q_\ell M_g
+ h c_\ell q_\ell \sum_{k=0}^{m-2}\norm{g_\ell(\theta_{k+1})-g_\ell(\theta_k)} \notag\\
&\le
h c_\ell q_\ell M_g
+ h c_\ell q_\ell L_g \sum_{k=0}^{m-2}\norm{\theta_{k+1}-\theta_k}.
\label{eq:Rell-bound}
\end{align}

Let $N_{j,m}$ count the firings of block $j$ before step $m-1$. Since
\[
N_{j,m}\le \frac{T}{hq_j}+1,
\]
the total variation of the periodic trajectory is bounded by
\begin{align*}
\sum_{k=0}^{m-2}\norm{\theta_{k+1}-\theta_k}
&\le hM_g\sum_{j=1}^Lq_jc_jN_{j,m}\\
&\le M_g\sum_{j=1}^Lc_j(T+hq_j)\\
&\le M_g C_c(T+1),
\end{align*}
where $C_c:=\sum_{j=1}^Lc_j$ and the last line uses $hq_j\le\rho_h\le1$. Substitution into \eqref{eq:Rell-bound} gives
\[
\norm{R_{h,m}^{(\ell)}}
\le
h c_\ell q_\ell M_g\big(1+L_gC_c(T+1)\big).
\]
Using the triangle inequality across blocks and $hq_\ell\le\rho_h$,
\[
\eta_h(T)
\le
\rho_h M_g C_c\big(1+L_gC_c(T+1)\big).
\]
Combining this estimate with Theorem~\ref{thm:forward} and $N_h(T)=0$ gives
\[
\sup_{t\in[0,T]}\norm{\bar\theta_h(t)-\theta(t)}
\le C_T^{\rm per}(h+\rho_h),
\]
after absorbing constants. This proves \eqref{eq:periodic-trajectory-bound}.

\subsection{Proof of Theorem~\ref{thm:sparse-periodic}: Constructive Converse}

We first verify stability rather than assume it. Global Lipschitz continuity gives $\norm{f_\ell(z)}\le K_f\norm{z}+B_0$ for constants $K_f,B_0>0$. Let $I_{\ell,k}=\one\{k\equiv r_\ell(h)\pmod{q_\ell(h)}\}$ and $\beta_k=h\sum_{\ell=1}^Lq_\ell(h)I_{\ell,k}$. The triangle inequality gives $\norm{z_{k+1}}\le(1+K_f\beta_k)\norm{z_k}+B_0\beta_k$. Each block fires at most $T/(hq_\ell(h))+1$ times, so for $n\le\lfloor T/h\rfloor$ and all sufficiently small $h$,
\[
\sum_{k=0}^{n-1}\beta_k
\le \sum_{\ell=1}^L\big(T+hq_\ell(h)\big)
\le L(T+1),
\]
because $\rho_h\to0$. Discrete Gr\"onwall gives the period-independent bound
\[
\max_{0\le k\le\lfloor T/h\rfloor}\norm{z_k}
\le \big(\norm{z_0}+B_0L(T+1)\big)
\exp\!\big(K_fL(T+1)\big).
\]
The exact solution is also bounded on $[0,T]$, so a compact convex ball $\mathcal K$ contains both trajectories uniformly in $h$. Apply the periodic upper bound just proved on this ball with $g_\ell=f_\ell$ and $c_\ell=1$. Its averaged field is $(f_1,\ldots,f_L)$, $\eta_h(T)\le \widetilde C_T\rho_h$, and $N_h(T)=0$. Theorem~\ref{thm:forward} yields
\[
\sup_{t\in[0,T]}\norm{\bar z_h(t)-z(t)}
\le
C_T\big(h+\widetilde C_T\rho_h\big),
\]
which is exactly \eqref{eq:backward-bound} after renaming the constant.

\subsection{Proof of Theorem~\ref{thm:sparse-periodic}: Vanishing Density}

For $q(h)=\lceil h^{-\beta}\rceil$, a block fires on a fraction
$1/q(h)+O(h)=\Theta(h^\beta)$ of the $O(1/h)$ micro-steps because $\beta\in(0,1)$. Moreover,
\[
\rho_h=hq(h)=\Theta(h^{1-\beta}).
\]
Substitution into \eqref{eq:backward-bound} proves the upper bound in \eqref{eq:density-accuracy}. The matching lower rate follows from the argument below.

\subsection{Proof of Theorem~\ref{thm:sparse-periodic}: Matching Lower Bound}

Let $\ell_h$ be a block attaining $q_{\ell_h}(h)=\max_\ell q_\ell(h)$ and choose a unit vector $u_\ell$ in every block. For the constant ODE $\dot z^{(\ell)}=u_\ell$, coordinate $\ell_h$ of $\bar z_h$ changes only when that block fires. It has at most
\[
J_h\le \frac{T}{h q_{\ell_h}(h)}+1
=\frac{T}{\rho_h}+1
\]
jumps on $[0,T]$. These jumps partition the interval into at most $J_h+1$ subintervals on which this coordinate is constant. At least one such interval has length
\[
\Delta_h\ge \frac{T}{J_h+1}
\ge \frac{T\rho_h}{T+2\rho_h}.
\]
On an interval of length $\Delta_h$, any constant differs from the unit-speed path at one of the two limiting endpoints by at least $\Delta_h/2$. The product norm dominates the error of coordinate $\ell_h$, so
\[
\sup_{t\in[0,T]}\norm{\bar z_h(t)-z(t)}
\ge \frac{T\rho_h}{2(T+2\rho_h)},
\]
which proves \eqref{eq:periodic-lower-bound}. The right-hand side tends to zero if and only if $\rho_h\to0$, proving universal necessity. For $q(h)=\lceil h^{-\beta}\rceil$, it is $\Omega(h^{1-\beta})$, completing the sharp density--accuracy claim.

\subsection{Proof of Corollary~\ref{cor:write-complexity}}

The stability estimate in the constructive-converse proof makes the constant $C_T'$ in \eqref{eq:backward-bound} uniform over the ODE class specified in Corollary~\ref{cor:write-complexity}. For sufficiently small $\epsilon$, set $\delta=\epsilon/(2C_T')$, choose $h\le\delta/2$, and take the common period $q=\lfloor\delta/h\rfloor$. Then $\delta/2\le hq\le\delta$, so \eqref{eq:backward-bound} gives error at most $C_T'(h+hq)\le3\epsilon/4$. Each block fires at most
\[
\frac{T}{hq}+1\le \frac{2T}{\delta}+1
=O(T/\epsilon)
\]
times.

For the lower bound, $J$ writes divide $[0,T]$ into at most $J+1$ intervals on which a held scalar state is constant. One interval has length at least $T/(J+1)$. Since the exact path $z(t)=t$ changes by that interval length, the triangle inequality at its two limiting endpoints gives \eqref{eq:write-lower-bound}. Error at most $\epsilon$ therefore requires $J\ge T/(2\epsilon)-1$, matching the upper order.

\subsection{Proof of Theorem~\ref{thm:slow-fast}}

Let
\[
r(t):=x^\varepsilon(t)-\phi(y^\varepsilon(t)),
\qquad
\rho(t):=\norm{r(t)}.
\]
Since $\phi$ is $C^1$ and $\dot y^\varepsilon=g_y(x^\varepsilon,y^\varepsilon)$,
\[
\dot r(t)
=
\varepsilon^{-1}g_x(x^\varepsilon,y^\varepsilon)
-D\phi(y^\varepsilon)g_y(x^\varepsilon,y^\varepsilon).
\]
When $\rho(t)>0$, using the upper Dini derivative of $\rho$ and the one-sided contraction assumption,
\begin{align*}
D^+\rho(t)
&\le
\varepsilon^{-1}
\frac{\langle r(t),g_x(x^\varepsilon(t),y^\varepsilon(t))\rangle}
{\rho(t)} \\
&\quad
+ \norm{D\phi(y^\varepsilon(t))}
\norm{g_y(x^\varepsilon(t),y^\varepsilon(t))} \\
&\le
-\frac{\lambda}{\varepsilon}\rho(t)+L_\phi M_y,
\end{align*}
while if $\rho(t)=0$ then $g_x(\phi(y^\varepsilon(t)),y^\varepsilon(t))=0$, so directly
$D^+\rho(t)\le L_\phi M_y$ and the same bound holds. Gr\"onwall's inequality gives
\begin{equation}
\label{eq:fast-tube-proof}
\rho(t)
\le
e^{-\lambda t/\varepsilon}r_0
+\frac{\varepsilon L_\phi M_y}{\lambda}
\qquad \forall\,t\in[0,T].
\end{equation}
It also gives the integral bound
\begin{equation}
\label{eq:fast-integral-proof}
\int_0^T \rho(s)\,ds
\le
\frac{\varepsilon r_0}{\lambda}
+\frac{\varepsilon L_\phi M_yT}{\lambda}.
\end{equation}

Now let $e(t):=y^\varepsilon(t)-\bar y(t)$. By Lipschitz continuity of $g_y$ and $\phi$,
\begin{align*}
D^+\norm{e(t)}
&\le
\norm{g_y(x^\varepsilon(t),y^\varepsilon(t))
-g_y(\phi(\bar y(t)),\bar y(t))} \\
&\le
L_y\norm{x^\varepsilon(t)-\phi(y^\varepsilon(t))}\\
&\quad
+L_y\norm{\phi(y^\varepsilon(t))-\phi(\bar y(t))}\\
&\quad
+L_y\norm{y^\varepsilon(t)-\bar y(t)} \\
&\le
L_y\rho(t)+L_y(1+L_\phi)\norm{e(t)}.
\end{align*}
Since $e(0)=0$, Gr\"onwall's inequality and \eqref{eq:fast-integral-proof} imply
\[
\begin{aligned}
\sup_{t\in[0,T]}\norm{y^\varepsilon(t)-\bar y(t)}
&\le
\exp\!\big(L_y(1+L_\phi)T\big)L_y\\
&\quad \times
\left(
\frac{\varepsilon r_0}{\lambda}
+\frac{\varepsilon L_\phi M_yT}{\lambda}
\right)
=B_\varepsilon(T).
\end{aligned}
\]
The slow-block estimate \eqref{eq:slow-reduction-bound} follows from the triangle inequality:
\[
\begin{aligned}
\norm{\bar y_h(t)-\bar y(t)}
&\le
\norm{\bar y_h(t)-y^\varepsilon(t)}
+\norm{y^\varepsilon(t)-\bar y(t)}\\
&\le
\delta_h^\varepsilon(T)+B_\varepsilon(T).
\end{aligned}
\]
For the fast block, for any $t\in[\tau,T]$,
\begin{align*}
&\norm{\bar x_h(t)-\phi(\bar y(t))}\\
&\le
\norm{\bar x_h(t)-x^\varepsilon(t)}
+\norm{x^\varepsilon(t)-\phi(y^\varepsilon(t))}\\
&\quad
+L_\phi\norm{y^\varepsilon(t)-\bar y(t)} \\
&\le
\delta_h^\varepsilon(T)
+e^{-\lambda \tau/\varepsilon}r_0\\
&\quad
+\frac{\varepsilon L_\phi M_y}{\lambda} \\
&\quad
+L_\phi B_\varepsilon(T),
\end{align*}
where we used \eqref{eq:fast-tube-proof} and the slow-block bound. This proves \eqref{eq:fast-manifold-bound}.

\begin{figure*}[t]
\centering
\resizebox{0.98\textwidth}{!}{\input{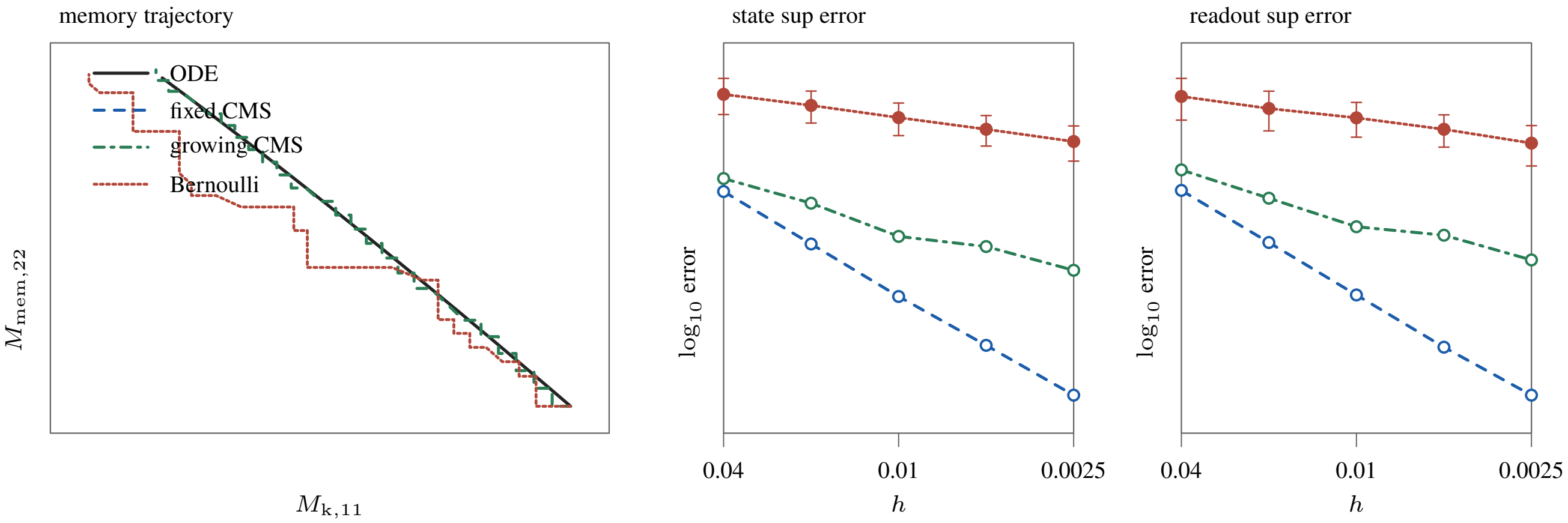}}
\caption{Supplementary numerical illustration using six coupled $2\times2$ writable memories with scaled HOPE drift \eqref{eq:hope-drift}. Left: an ODE trajectory and sparse realizations at $h=0.005$. Center/right: state and retrieval-readout sup errors. For fixed CMS, growing CMS, and Bernoulli clocks, state slopes are $0.97/0.43/0.23$ and readout slopes are $0.97/0.41/0.22$, close to the respective predictions $1$, $1/2$, and $1/4$.}
\label{fig:clock-convergence}
\end{figure*}

\section{CMS and HOPE Specialization}
\label{app:cms-hope}

Equation~71 of the published NL paper assigns CMS level $\ell$ a chunk $\mathcal B_{\ell,k}$ of size $C_\ell$ and, at a chunk boundary, sums the optimizer residuals $f_\ell$ over that chunk. Its parameter increment has the form
\[
\theta_{k+1}^{(\ell)}-\theta_k^{(\ell)}
=-\one\{k\equiv r_\ell\!\!\pmod{C_\ell}\}
\sum_{t\in\mathcal B_{\ell,k}}
\eta_{\ell,t}f_\ell(\theta_t,X_t).
\]
Set $\eta_{\ell,t}=h\bar\eta_{\ell,t}$ and define the normalized chunk residual
\[
\widehat g_{\ell,k}^{(h)}:=\frac{1}{C_\ell}
\sum_{t\in\mathcal B_{\ell,k}}
\bar\eta_{\ell,t}f_\ell(\theta_t,X_t).
\]
Substitution gives
\begin{equation}
\label{eq:cms-clock}
\theta_{k+1}^{(\ell)}=\theta_k^{(\ell)}
-hC_\ell\one\{k\equiv r_\ell\!\!\pmod{C_\ell}\}
\widehat g_{\ell,k}^{(h)}.
\end{equation}
Hence $q_\ell=C_\ell$, $a_{\ell,k}=C_\ell\one\{k\equiv r_\ell\pmod{C_\ell}\}$, and $G_\ell=-\widehat g_\ell^{(h)}$. The context at the boundary records the chunk aggregate, including its within-chunk state history. Writing $\widehat g_{\ell,k}^{(h)}=g_\ell(\theta_k)+\xi_{\ell,k}^{(h)}$ separates the periodic clock discrepancy from all sampling, dependence, and within-chunk mean mismatch in Assumption~\ref{ass:noise}. Theorem~\ref{thm:sparse-periodic} applies when that residual vanishes cumulatively; periodic timing alone does not guarantee this condition.

For a writable HOPE memory, suppress the block index and start from Equation~88 of the published NL paper:
\[
M^+=M(\alpha I-\eta\kappa\kappa^\top)
-\eta\nabla_M\mathcal L(M;\kappa,\widehat v).
\]
With $\eta=h\widetilde\eta$ and $\alpha=1-h\lambda$,
\begin{equation}
\label{eq:hope-drift}
M^+-M=h\left[-\lambda M
-\widetilde\eta\left(M\kappa\kappa^\top
+\nabla_M\mathcal L(M;\kappa,\widehat v)\right)\right],
\end{equation}
The keys, targets, learning rates, and retention rates are generated by other writable memories, so stacking those memories makes the drift a coupled function of the augmented state. A chunkwise refresh multiplies the normalized chunk drift by the corresponding periodic clock. Lipschitz and stability conditions must still be verified on the trajectory of interest. Without the displayed rate scaling, the increments need not vanish with $h$, and Theorem~\ref{thm:forward} makes no claim about the production finite-step architecture.

The retention-only scalar case shows that the retention scaling is necessary for a uniform ODE interpretation. Fix $M_0\ne0$ and $\alpha\in(0,1)$, and consider $M_{k+1}=\alpha M_k$. For any continuous trajectory $m$ with $m(0)=M_0$, the piecewise-constant interpolation satisfies $\bar M_h(h)=\alpha M_0$, and therefore
\[
\begin{aligned}
\liminf_{h\downarrow0}\sup_{t\in[0,T]}
\abs{\bar M_h(t)-m(t)}
&\ge \lim_{h\downarrow0}\abs{\alpha M_0-m(h)}\\
&=(1-\alpha)\abs{M_0}>0.
\end{aligned}
\]
Every ODE trajectory is continuous, so fixed retention cannot converge uniformly to an ODE with the same initial state. The scaling $\alpha=1-h\lambda$ removes this one-step obstruction and produces the finite drift in \eqref{eq:hope-drift}.

\section{Numerical Illustration Details}
\label{app:numerics}

The included ancillary Python~3 script regenerates Figure~\ref{fig:clock-convergence}. It instantiates the six writable HOPE memories, ordered as $(\mathrm{k},\mathrm{v},\mathrm{q},\eta,\alpha,\mathrm{mem})$, as $2\times2$ matrices $M_u$, $u=0,\ldots,5$, with squared retrieval loss $\mathcal L_u(M_u;\kappa_u,v_u)=\tfrac12\norm{M_u\kappa_u-v_u}^2$.
Writing $u^-$ and $u^+$ for the cyclic neighboring blocks, the generated key and target are
\begin{align*}
\kappa_u={}&\left(
\tanh(0.4+0.35M_{u^-,11}+0.15M_{u^+,22}),\right.\\
&\left.\qquad\tanh(-0.3+0.25M_{u^-,21}-0.20M_{u^+,12})
\right),\\
v_u={}&\left(
\tanh(0.2+0.40M_{u^+,11}-0.10M_{u^-,22}),\right.\\
&\left.\qquad\tanh(-0.1+0.30M_{u^+,22}+0.20M_{u^-,12})
\right).
\end{align*}
We use $\lambda_u=0.15+0.02u$ and $\widetilde\eta_u=0.25+0.03u$. Substituting $\nabla_M\mathcal L_u=(M_u\kappa_u-v_u)\kappa_u^\top$ into \eqref{eq:hope-drift} gives the simulated coupled matrix drift exactly.

We use horizon $T=2$, reference step $10^{-4}$, and tested steps $h\in\{0.04,0.02,0.01,0.005,0.0025\}$. The flattened state has 24 coordinates, initialized by $z_n(0)=0.28\sin(0.7(n+1))+0.12\one\{n\equiv0\pmod3\}$. We report maximum gridwise stacked Frobenius state error and Euclidean error in the 12-dimensional retrieval readout $\psi(z):=(M_u\kappa_u)_{u=0}^5$.

Fixed CMS clocks use periods $(2,3,4,5,6,7)$ and residues $(0,1,2,0,3,1)$. Growing clocks use $q_u=\lceil h^{-1/2}\rceil+(u\bmod3)$ and residue $u\bmod q_u$. Bernoulli clocks fire independently with probability $p_h=h^{1/2}$ and amplitude $1/p_h$.

The displayed path uses $h=0.005$ and seed 7; error bars are mean plus or minus one sample standard deviation over seeds 1000--1063. Ordinary least squares on the five log--log points gives state slopes $0.968$, $0.432$, and $0.225$, and readout slopes $0.973$, $0.411$, and $0.216$, for fixed CMS, growing CMS, and Bernoulli clocks. We used Python 3.9.12 on a 10-core Apple M1 Max CPU, 32 GB memory, and macOS 26.5.1, with no dataset, accelerator, external package, or tuning.

\end{document}